\documentclass[letterpaper]{article}
\usepackage{aaai2027}
\usepackage[hyphens]{url}
\usepackage{graphicx}
\usepackage{natbib}
\usepackage{caption}
\usepackage{amsmath,amssymb}
\usepackage{booktabs}
\usepackage{algorithm}
\usepackage{algorithmic}

\title{Before the Target Is Made: Reducing Mask-Induced Target-Coordinate Mismatch in Time-Series Pretraining}
\author{
    Taihua Chen\textsuperscript{\rm 1,\rm 2},
    Tailin Zhan\textsuperscript{\rm 1},
    Wenhao Li\textsuperscript{\rm 1,\rm 2},
    Yixin Zhang\textsuperscript{\rm 3},
    Xuanbing Zhu\textsuperscript{\rm 4},
    Xiang Ma\corresponding\textsuperscript{\rm 1}
}
\affiliations{
    \textsuperscript{\rm 1}Shandong University, Jinan, China\\
    \textsuperscript{\rm 2}Shenzhen Loop Area Institute, Shenzhen, China\\
    \textsuperscript{\rm 3}Jinan-NTU Green Technology Research Institute (GreenTRI), Nanyang Technological University, Singapore\\
    \textsuperscript{\rm 4}Dalian University of Technology, Dalian, China\\
    cfair-cth@mail.sdu.edu.cn, tailinzhan@mail.sdu.edu.cn, wenhao.li@mail.sdu.edu.cn,\\
    zhangyixin9610@gmail.com, zhuxuanbing@mail.dlut.edu.cn, xiangma@sdu.edu.cn
}

\begin{document}

\maketitle

\begin{abstract}
Masked prediction provides scalable supervision for time-series foundation models by transforming observed sequences into reconstruction tasks. Yet in normalized masked pretraining, a mask changes more than what the model sees: it determines the visible-subset statistics that set the origin and scale of hidden-target coordinates, a phenomenon we call \emph{target-coordinate mismatch}. Mean mismatch shifts target locations, whereas scale mismatch rescales the same raw residual and changes its effective training weight. These mask-dependent coordinate changes destabilize normalized supervision across pretraining instances and hinder optimization. We therefore introduce \textbf{Mi}smatch-Guided \textbf{M}ask \textbf{S}ampling (MiMS). Before target construction, MiMS evaluates candidate masks against full-series statistics and softly reweights the underlying masking-protocol distribution toward candidates with smaller mean and scale mismatch. Afterward, the Calibrated Linear-Bulk Transform sets an unseen-length-adaptive threshold to retain a broad exact-linear target region. Under fixed parameter and training budgets, we evaluate MiMS on real-world time series using multiple masking protocols. Across TIME and GIFT-Eval, MiMS consistently improves the corresponding masking protocols in encoder-only models and transfers to representative protocols in other architectures; the gains persist throughout training and coincide with lower target-coordinate mismatch in the realized masks.
\end{abstract}

\begin{links}
    \link{Code}{https://github.com/Taihuachen-cfair/MiMS}
\end{links}

\section{Introduction}

Time-series forecasting informs decisions in energy, transportation, healthcare, finance, and many other domains~\cite{APN,TimeMosaic,DTAF,Guo2026}. Models specialized for individual datasets and forecasting horizons have made substantial progress~\cite{Recast,xPatch}, yet the diversity of deployment settings has driven the pursuit of time-series foundation models~(TSFM) that generalize across domains, horizons, and downstream tasks~\cite{Time-MoE,Timer,Moment}. These models learn reusable temporal representations through large-scale pretraining on heterogeneous temporal corpora. Drawing on masked modeling in language and vision~\cite{bert,MAE}, time-series masked prediction supplies scalable supervision by hiding part of each observed sequence and reconstructing it from the remainder. This hide-and-reconstruct strategy has been instantiated in encoder-only~\cite{PatchTST-FM-R1,timesbert}, decoder-only~\cite{Toto2,moirai2,Timer-s1}, and other architectures~\cite{tirex,flowstate}. Across these designs, a mask is commonly understood as specifying the temporal evidence available to the model and the content it must reconstruct.

\begin{figure}[t]
    \centering
    \includegraphics[width=\columnwidth]{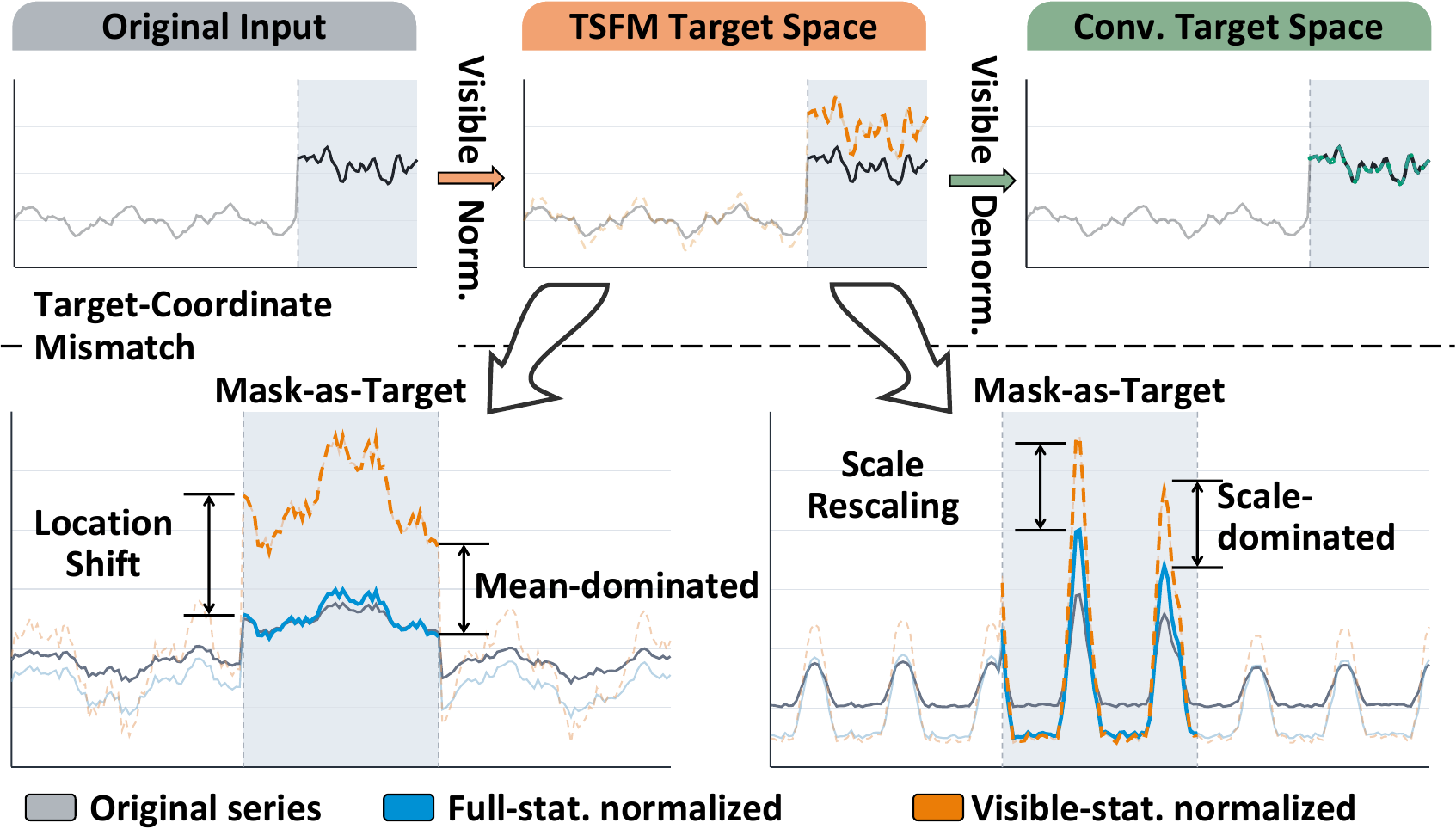}
    \caption{Target construction and target-coordinate mismatch. Upper: normalized TSFM and conventional target spaces. Lower: target-location shift and scale rescaling dominated by visible-subset mean and scale.}
    \label{fig:target-coordinate-mismatch}
\end{figure}

However, an overlooked aspect of masking is that it also determines the target coordinate system in normalized masked pretraining. In standard masked objectives for language and vision, mask selection ordinarily determines which targets are hidden, while the convention used to represent them remains independent of that selection~\cite{T5,SimMIM}. Normalized time-series pretraining departs from this pattern because the visible subset also supplies the statistics used to represent hidden targets. As shown in the upper part of Figure~\ref{fig:target-coordinate-mismatch}, conventional reversible forecasting returns the normalized representation to the original target space through de-normalization~\cite{PatchTST,RevIN}, whereas normalized TSFM pretraining retains the target space defined by visible-subset normalization~\cite{PatchTST-FM-R1,Toto2}. In this setting, the mean and scale of the visible subset set the origin and unit of the hidden-target coordinates in which reconstruction is directly optimized. The selected mask therefore determines the visible evidence, hidden content, and target coordinate system that together constitute a \emph{mask-induced supervision instance}.

Consequently, even under a fixed mask topology and budget, legal masks can leave visible subsets with different means and scales, thereby constructing supervision instances under different origins and units. Taking the coordinates defined by each series' own full-series statistics as the corresponding no-mask reference makes these deviations explicit. As illustrated in the lower part of Figure~\ref{fig:target-coordinate-mismatch}, mean mismatch shifts normalized target locations, whereas scale mismatch rescales the same raw residual and changes its effective training weight. We call these mask-induced deviations \emph{target-coordinate mismatch}. By forcing the objective to operate on targets whose origins and units shift across pretraining instances, this mismatch destabilizes the normalized supervision space, introduces mask-dependent distortions into target placement and loss weighting, and ultimately undermines optimization. A post-construction $\mathrm{asinh}$ transform can improve training stability~\cite{Chronos2,Toto2,Timer-s1}, but leaves unchanged the visible-subset statistics that determine the targets' origin and scale.

We therefore introduce MiMS, a method for \textbf{Mi}smatch-Guided \textbf{M}ask \textbf{S}ampling, to reduce target-coordinate mismatch before target construction. MiMS anchors each series to its full-series statistics, which provide a standardized coordinate convention in the absence of masking, and softly reweights the base masking-protocol distribution toward candidates whose remaining-visible statistics better match that reference. Rather than replacing the underlying masking protocol, MiMS treats it as a proposal mechanism and changes only the relative preference among legal candidates. The resulting distribution preserves stochastic selection within the topology and budget of the underlying masking protocol while favoring more consistently conditioned supervision. Because candidates are compared within their source series, the rule applies across heterogeneous levels and amplitudes. The selected mask then constructs the actual supervision instance and its normalized targets.

After coordinate construction, the Calibrated Linear-Bulk Transform (BulkCal) replaces the global contraction of $\mathrm{asinh}$ with an unseen-length-adaptive threshold that preserves a broad exact-linear target region and smoothly compresses only threshold exceedances. Under fixed parameter and training budgets, we evaluate MiMS with multiple masking protocols in encoder pretraining and representative protocols in decoder-only pretraining. Across TIME~\cite{TIME} and GIFT-Eval~\cite{GIFT-Eval}, MiMS consistently improves the corresponding base masking protocols; gains extend across architectures, persist throughout training, and accompany lower mismatch in realized masks.

Our contributions are threefold:
\begin{itemize}
    \item We identify target-coordinate mismatch: legal masks shift or rescale target coordinates, degrading the effectiveness of normalized supervision.
    \item We propose MiMS for lower-mismatch mask sampling before target construction and BulkCal for unseen-length calibration of an exact-linear target bulk.
    \item Under fixed budgets, MiMS improves TIME and GIFT-Eval across multiple masking protocols; gains extend across architectures, persist across checkpoints, and coincide with lower realized mismatch.
\end{itemize}

\section{Related Work}

\subsection{Time-Series Foundation Models}

Time-series foundation models pretrain on large, heterogeneous temporal corpora to support zero-shot forecasting, cross-domain transfer, adaptation with limited supervision, and general-purpose time-series analysis~\cite{TimesFM,Liang2024}. Early formulations followed a clear architectural division: encoder-based models used masked reconstruction to learn contextual temporal representations~\cite{Moirai,Moment}, whereas decoder-only models used autoregressive objectives for next-value prediction~\cite{Timer}. As TSFM pretraining has matured, masking has expanded beyond this initial encoder-centric role to appear in patch-based encoders~\cite{PatchTST-FM-R1}, decoder-only models~\cite{moirai2,Toto2}, and other sequence-modeling architectures~\cite{Reverso, flowstate}. It has thus become a general mechanism for constructing temporal supervision across model families. TSFMs also widely use scaling or instance-wise normalization to accommodate heterogeneous levels and amplitudes~\cite{Timer,RevIN}. When hidden targets are normalized using observations left visible by a mask, the mask determines not only the available evidence and reconstruction content but also the coordinate system of the target itself---a role that has received comparatively little attention.

\subsection{Masking Patterns and Selection Policies}

Masked prediction constructs supervision by determining which observations remain visible and which must be inferred. Time-series pretraining primarily uses patch~\cite{moirai2,Moment}, span~\cite{Chronos2,Moirai}, or block masking~\cite{PatchTST-FM-R1,tirex}, with designs varying in masking ratio, granularity, and temporal arrangement. Language and vision provide a broader view of masking as a pretraining design choice: random token masking~\cite{bert} and patch masking~\cite{MAE} established scalable reconstruction objectives, while subsequent structured and adaptive policies explored content-dependent selection and masking difficulty~\cite{MaskedModelingSurvey,AdaMAE,SelfGuidedMAE}. Similar to these adaptive approaches, MiMS distinguishes the underlying corruption pattern from the policy used to select among its legal candidates. Its distinguishing signal is the visible-subset normalization statistics that construct hidden-target coordinates, while the patch, span, or block geometry and masking budget remain those of the underlying protocol.

\begin{figure*}[t]
    \centering
    \includegraphics[width=\textwidth]{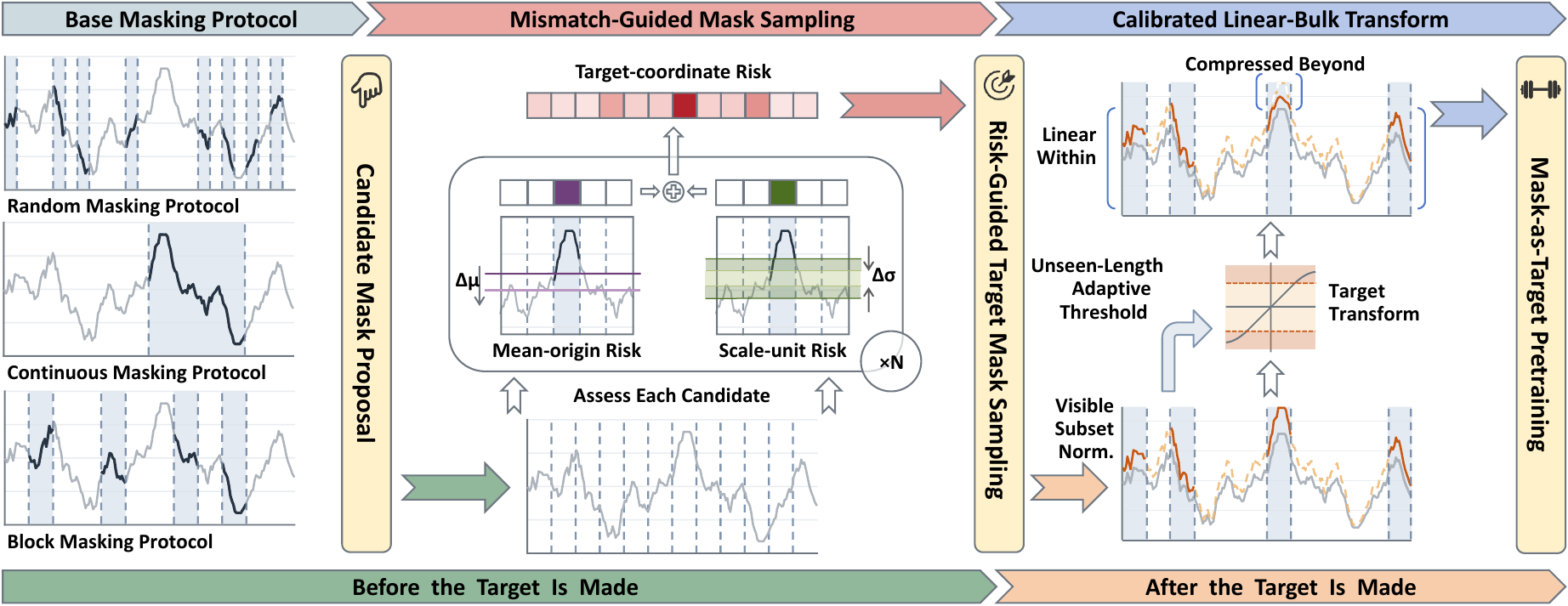}
    \caption{Framework of MiMS and BulkCal along the target-construction timeline. A base masking protocol produces candidate masks. Before target construction, MiMS evaluates each candidate's mean-origin and scale-unit risks and performs risk-guided mask sampling. After target construction, visible-subset normalization forms the masked targets, and BulkCal uses an unseen-length-adaptive threshold to retain an exact-linear target bulk while compressing threshold exceedances for pretraining.}
    \label{fig:method-overview}
\end{figure*}

\section{Method}

In this section, we introduce MiMS and BulkCal for improving normalized masked pretraining. As shown in Figure~\ref{fig:method-overview}, before the target is made, MiMS assesses the target-coordinate mismatch induced by candidate masks and softly favors candidates with lower mismatch. After the target is made from the selected mask, BulkCal retains an unseen-length-adaptive linear target region while smoothly compressing threshold exceedances.

\subsection{Masking Protocols in Pretraining}

Masked prediction provides time-series pretraining with scalable reconstruction supervision by hiding part of each observed sequence and predicting it from the remainder. Given a time series $x=(x_1,\ldots,x_L)$, a masking protocol $F$, and a masking budget $r$, let $m\sim F(\cdot\mid x,r)$ denote the realized mask. The mask partitions $x$ into visible context $x_{\bar m}$ and reconstruction content $x_m$, thereby specifying the temporal evidence available to the model and the content on which reconstruction is supervised.

To expose where candidate selection can be changed without altering the masking topology or budget, we represent $F$ as a candidate proposal followed by a mask-composition rule:
\begin{equation}
m\sim\mathcal{A}_F\!\left(\mathcal{C}_F(x,r),\pi_F(\,\cdot\mid x,r),r\right).
\label{eq:base-mask-protocol}
\end{equation}
Here, $\pi_F$ assigns base probabilities to corruption units in the legal candidate space $\mathcal{C}_F(x,r)$, while $\mathcal{A}_F$ selects one candidate or samples multiple candidates without replacement and composes them into a final mask under the prescribed budget. A candidate may represent a patch position, a contiguous window, or a predefined block. For each protocol $F$, the \emph{Base sampler} draws uniformly from its legal candidates using the original composition rule $\mathcal{A}_F$.

\subsection{Mask-Induced Target-Coordinate Mismatch}

In normalized masked pretraining, the realized mask participates in constructing the numerical representation of its supervision. Let $\mu_v(m)$ and $\sigma_v(m)>0$ denote the mean and standard deviation of the visible values after causal imputation, including imputed values. Visible-subset normalization defines
\begin{equation}
\begin{gathered}
C_m(u)=\frac{u-\mu_v(m)}{\sigma_v(m)},\\
z_{v,t}(m)=C_m(x_t), \qquad t\in m.
\end{gathered}
\label{eq:mask-dependent-target}
\end{equation}
The coordinate map $C_m$ is shared by the visible input and hidden targets: $\mu_v(m)$ sets its origin, while $\sigma_v(m)$ sets its unit. The selected mask therefore jointly determines the visible evidence, hidden content, and coordinate system of the directly optimized supervision. Stabilizing this supervision space requires a mask-invariant anchor against which these coordinate changes can be compared.

Each training sequence provides such an anchor. In the absence of masking, its full-series mean $\mu_f$ and standard deviation $\sigma_f>0$ define the standardized coordinates $C_f(u)=(u-\mu_f)/\sigma_f$. Because these statistics use all observations in the instance and remain fixed across its candidate masks, $C_f$ provides a common reference for within-instance comparison while retaining instance-wise standardization across heterogeneous levels and amplitudes. Masking instead uses statistics from the remaining visible subset, yielding
\begin{equation}
\begin{gathered}
C_m(u)=a_m C_f(u)+b_m,\\
a_m=\frac{\sigma_f}{\sigma_v(m)},
\qquad
b_m=\frac{\mu_f-\mu_v(m)}{\sigma_v(m)}.
\end{gathered}
\label{eq:affine-coordinate-relation}
\end{equation}
This affine relation makes the target-coordinate mismatch described in the Introduction precise: $b_m$ shifts the center of the hidden targets, whereas $a_m$ rescales targets and the pinball loss associated with a fixed raw-space residual. Detailed derivations are provided in Appendix~\ref{app:target-centering}.

\subsection{MiMS: Mismatch-Guided Mask Sampling}

Together, the preceding analyses motivate a natural principle underlying MiMS: favoring legal candidates with smaller target-coordinate mismatch can yield more consistently conditioned supervision. We implement this principle by evaluating each candidate against the fixed full-series reference and softly reweighting the base proposal $\pi_F$ toward lower-risk candidates using bounded mean-origin and scale-unit risks. This reweighting preserves the legal candidate space, masking topology, budget, and composition rule; after sampling, the realized visible subset determines the actual target coordinates.

\paragraph{Mean-origin risk.} Mean mismatch displaces the origin of the normalized coordinates and thereby shifts hidden-target locations. For a candidate $c$, let $\mu_v(c)$ and $\sigma_v(c)$ denote the mean and standard deviation of the observations remaining visible after masking $c$. To compare candidates on a common scale, we normalize this displacement by the fixed full-series standard deviation:
\begin{equation*}
d_\mu(c)=\frac{|\mu_v(c)-\mu_f|}{\sigma_f}.
\end{equation*}
Thus, $d_\mu(c)=1$ denotes a mean shift of one full-series standard deviation. For sampling, the risk should remain insensitive to minor fluctuations near agreement while preventing extreme candidates from exerting unbounded influence. Inspired by the saturating response of the Hill function~\cite{Hill1910}, we define
\begin{equation*}
r_\mu(c)=\frac{\left(d_\mu(c)/\tau_\mu\right)^p}{1+\left(d_\mu(c)/\tau_\mu\right)^p}.
\end{equation*}
This mapping is zero at exact agreement, increases monotonically with origin displacement, and saturates toward one. The parameter $\tau_\mu$ specifies the displacement assigned half risk, while $p$ controls the response shape. We set $\tau_\mu=1$ and $p=2$, assigning half risk to a one-standard-deviation shift, with a quadratic response near zero and gradual saturation for large deviations.

\paragraph{Scale-unit risk.} Scale mismatch changes the coordinate unit, rescaling normalized targets and the effective weight of the same raw-space residual. Unlike additive mean displacement, scale mismatch is multiplicative: a $k$-fold amplification and its reciprocal compression should represent equally severe unit distortions. We therefore measure it using the absolute log ratio
\begin{equation*}
d_\sigma(c)=|\log \sigma_v(c)-\log \sigma_f|=|\log a_c|.
\end{equation*}
Here, $a_c=\sigma_f/\sigma_v(c)$ is the candidate-level counterpart of the affine scale factor $a_m$ in Equation~\ref{eq:affine-coordinate-relation}. Thus, $d_\sigma(c)=\log k$ corresponds to a $k$-fold scale difference in either direction. We then map this discrepancy to a bounded risk:
\begin{equation*}
r_\sigma(c)=1-e^{-d_\sigma(c)}.
\end{equation*}
Equivalently, $r_\sigma(c)$ is one minus the ratio of the smaller scale to the larger: it equals $0.5$ for a twofold difference, is approximately linear near agreement, and saturates toward one for extreme ratios.

\paragraph{Combined risk and proposal reweighting.} MiMS combines the complementary origin and unit risks as
\begin{equation}
r(x,c)=w_{\mathrm{scale}}r_\sigma(c)+w_{\mathrm{mean}}r_\mu(c),
\label{eq:combined-risk}
\end{equation}
with $w_{\mathrm{scale}}=0.6$ and $w_{\mathrm{mean}}=0.4$ throughout. Since both components lie in $[0,1]$, the combined risk remains bounded and is low only when the candidate preserves both the reference origin and unit. Before sampling, MiMS evaluates every candidate $c\in\mathcal{C}_F(x,r)$ once against the complete sequence: $\mu_v(c)$ and $\sigma_v(c)$ are computed from the counterfactual visible subset $x_{\bar c}$, and the resulting risk remains fixed throughout mask composition. MiMS then exponentially tilts the base proposal toward lower-risk candidates:
\begin{equation*}
q_{F,\lambda}(c\mid x,r)
\propto \pi_F(c\mid x,r)
\exp\!\left[-\lambda r(x,c)\right].
\end{equation*}
The distribution is normalized over $\mathcal{C}_F(x,r)$. For numerical stability, we subtract the minimum risk in the candidate set before exponentiation, which leaves the normalized probabilities unchanged. Thus, $\lambda=0$ recovers $\pi_F$, while, for a fixed candidate set, increasing $\lambda$ lowers expected risk without excluding any candidate assigned nonzero base probability.

\paragraph{Sampling and composing the final mask.} MiMS changes only the candidate-selection distribution, leaving the underlying protocol's legal candidate space, composition rule, topology, and budget unchanged. This separation also extends to composite protocols: after a constituent protocol is chosen according to the prescribed mixture probabilities, MiMS reweights only its legal candidates without changing either the constituent protocol or the overall masking-protocol rule. When several candidates are combined into one mask, however, the mean and scale of the jointly remaining observations generally cannot be obtained by averaging the statistics or risks evaluated for the candidates individually. Candidate-level statistics therefore guide sampling only. Once the final mask $m$ has been realized, we recompute $\mu_v(m)$ and $\sigma_v(m)$ directly from $x_{\bar m}$ and use these realized-mask statistics to construct the normalized inputs and targets in Equation~\ref{eq:mask-dependent-target}.

\subsection{BulkCal: Calibrated Linear-Bulk Transform}

MiMS reduces target-coordinate mismatch before target construction. Independently, the constructed normalized targets may still contain extreme values. BulkCal handles these extremes after target construction. Unlike prior $\mathrm{asinh}$ transforms, which apply the same pointwise compression regardless of the unseen-set size~\cite{Chronos2,Falcon-X,Timer-s1}, we account for the growth of the typical maximum magnitude with the number of unseen targets to calibrate the compression threshold, thereby adapting the onset of compression to the task-dependent extreme-value scale.

\paragraph{Unseen-length-calibrated threshold.} BulkCal should preserve target magnitudes that can ordinarily arise in the current reconstruction task and compress only unusually large threshold exceedances. The appropriate threshold depends on the number of targets reconstructed jointly: even when individual targets follow the same standardized reference distribution, a larger target set is more likely to contain a large absolute value. Let $L_{\mathrm{us}}$ denote the number of valid unseen target values entering the reconstruction loss for the current sample and variate. Under the Gaussian reference model, the absolute maximum grows on the scale $\sqrt{2\log L_{\mathrm{us}}}$; a formal asymptotic derivation is provided in Appendix~\ref{app:bulkcal-threshold}. We therefore use this extreme-growth scale to adapt the exact-linear boundary to the unseen length:
\begin{equation*}
\tau(L_{\mathrm{us}})
=
k\sqrt{2\log(1+L_{\mathrm{us}})},
\end{equation*}
where the additive offset regularizes the calibration for short unseen sets and $k>0$ sets the width of the exact-linear region; we conservatively use $k=4$ throughout. The Gaussian reference provides the length-dependent calibration scale for BulkCal.

\paragraph{BulkCal transform.} Given the calibrated threshold $\tau$, BulkCal preserves normalized targets whose magnitudes do not exceed the threshold and uses a fixed square-root continuation beyond it. This continuation corresponds to the square-root member of the Box--Cox power family~\cite{BoxCox1964}. Restoring the scale $\tau$ and extending the transform symmetrically about zero gives
\begin{equation*}
T_{\mathrm{BC}}(z)
=
\begin{cases}
z, & |z|\leq\tau,\\
\operatorname{sign}(z)\tau
\left(2\sqrt{|z|/\tau}-1\right), & |z|>\tau.
\end{cases}
\end{equation*}
The shift and scaling make the outer branch meet the identity map with unit derivative at $|z|=\tau$, so the complete transform is continuous and first-order smooth. Beyond the threshold, its marginal sensitivity decreases as $(|z|/\tau)^{-1/2}$, producing sublinear but unbounded growth. BulkCal therefore preserves the calibrated target bulk exactly while reducing sensitivity to threshold exceedances through a fixed continuation geometry. The parameter $k$ controls where this continuation begins by setting the width of the exact-linear region and is the only tunable parameter of the transform.

\subsection{Training Objective and Efficient Implementation}

\paragraph{End-to-end training objective.} Given a masking protocol $F$, MiMS first reweights its legal candidates and samples a realized mask $m$, which determines the visible context, reconstruction content, and normalized targets $C_m(x_t)$. BulkCal then transforms the constructed targets, and pretraining minimizes the pointwise quantile pinball loss between the model predictions and $T_{\mathrm{BC}}(C_m(x_t))$ over masked positions. This completes the pipeline from mask-protocol selection, through MiMS-guided target construction and BulkCal transformation, to the final pretraining objective.

\paragraph{Efficient data-side implementation.} Both MiMS and BulkCal operate in the data-processing pipeline, making efficient implementation important for minimizing GPU waiting. BulkCal requires only a single pointwise pass over the constructed targets. Although MiMS evaluates $C$ legal candidates, counts, sums, and squared sums are computed once over the length-$L$ sequence; prefix moments provide continuous-window statistics, while patch and block statistics follow by subtracting candidate moments from the full-series moments. This reduces candidate assessment from a naive $O(CL)$ scan to $O(L+C)$ data-side computation, with no additional model forward pass.

\section{Experiments}


\subsection{Experimental Setup}

\paragraph{Pretraining setup.} Our primary experiments use the encoder-only Transformer architecture of PatchTST-FM~\cite{PatchTST-FM-R1}, with other architectures evaluated separately. Because direct optimization over heterogeneous time-series targets can be unstable~\cite{PatchTST-FM-R1,Chronos2}, we use BulkCal by default and compare it with $\mathrm{asinh}$ in the target-transform ablation. Unless otherwise specified, we use $\lambda=4$ for MiMS. Pretraining uses independent univariate sequences derived from real-world series, primarily from LOTSA~\cite{Moirai} and UTSD~\cite{Timer}, after deduplication and exclusion of overlap with GIFT-Eval and TIME source datasets; Appendix~\ref{app:datasets} details the datasets and preprocessing. The reconstruction objective uses nine quantile levels throughout and models are pretrained for 100K steps. Appendix~\ref{app:models} provides the model architecture and parameter details.

\paragraph{Masking protocols.} We sample the masking ratio uniformly from $[0.15,0.5]$ and instantiate the proposal interface in Equation~\ref{eq:base-mask-protocol} with four controlled protocols covering the masking forms currently used across TSFMs: \textbf{(1) Random} uses dispersed corruption candidates; \textbf{(2) Continuous} masks a fixed-length span from any legal start; \textbf{(3) Block} groups consecutive patches and samples a fixed number of blocks; and \textbf{(4) Mix} selects Random or Continuous equiprobably. Appendix~\ref{app:masking} provides formal definitions of these protocols.

\paragraph{Evaluation.} To test whether a stable pretraining normalization space improves downstream generalization, we evaluate zero-shot forecasting on TIME~\cite{TIME} and GIFT-Eval~\cite{GIFT-Eval}. TIME provides next-generation, leakage-free evaluation with systematically validated datasets and tasks, while GIFT-Eval is widely adopted for evaluating time-series foundation models. We report MASE, CRPS, sMAPE, and MSIS under each benchmark's evaluation protocol.

\begin{table*}[t]
\centering
\begin{tabular}{llcccccccc}
\toprule
& & \multicolumn{4}{c}{TIME} & \multicolumn{4}{c}{GIFT-Eval} \\
\cmidrule(lr){3-6}\cmidrule(lr){7-10}
Masking protocol & Sampler & MASE $\downarrow$ & CRPS $\downarrow$ & sMAPE $\downarrow$ & MSIS $\downarrow$ & MASE $\downarrow$ & CRPS $\downarrow$ & sMAPE $\downarrow$ & MSIS $\downarrow$ \\
\midrule
Random     & Base & 0.706 & 0.586 & 0.751 & 0.589 & 0.806 & 0.545 & 0.982 & \textbf{0.471} \\
           & MiMS & \textbf{0.699} & \textbf{0.582} & \textbf{0.747} & \textbf{0.584} & \textbf{0.801} & \textbf{0.538} & \textbf{0.978} & 0.486 \\
Continuous & Base & 0.732 & 0.612 & 0.779 & 0.610 & 0.804 & 0.546 & 0.989 & 0.480 \\
           & MiMS & \textbf{0.724} & \textbf{0.602} & \textbf{0.765} & \textbf{0.600} & \textbf{0.795} & \textbf{0.527} & \textbf{0.968} & \textbf{0.468} \\
Block      & Base & 0.700 & 0.582 & 0.747 & 0.582 & 0.794 & 0.530 & 0.974 & 0.471 \\
           & MiMS & \textbf{0.695}$^{*}$ & \textbf{0.577}$^{*}$ & \textbf{0.745} & \textbf{0.577}$^{*}$ & \textbf{0.777} & \textbf{0.516} & \textbf{0.954} & \textbf{0.454}$^{*}$ \\
Mix        & Base & 0.703 & 0.589 & 0.750 & 0.585 & 0.793 & 0.534 & 0.969 & 0.482 \\
           & MiMS & \textbf{0.698} & \textbf{0.579} & \textbf{0.742}$^{*}$ & \textbf{0.581} & \textbf{0.768}$^{*}$ & \textbf{0.513}$^{*}$ & \textbf{0.941}$^{*}$ & \textbf{0.457} \\
\bottomrule
\end{tabular}
\caption{Forecasting results under matched masking protocols. Each MiMS row differs from its paired Base row only in candidate-probability reweighting. Lower values are better. \textbf{Bold} indicates the better result within each Base--MiMS pair, and $^{*}$ marks the best result for each metric within a benchmark.}
\label{tab:main-results}
\end{table*}

\subsection{Main Results}

\paragraph{Protocol comparison.} MiMS improves forecasting performance across masking protocols and benchmarks, outperforming the paired Base sampler in 31 of the 32 protocol--metric comparisons in Table~\ref{tab:main-results}: all 16 on TIME and 15 of 16 on GIFT-Eval. These absolute reductions are meaningful at the resolution of current TSFM leaderboards.\footnote{For reference, representative public models differ by 0.001 MASE and 0.005 CRPS on TIME and by approximately 0.010 on both GIFT-Eval metrics. Our corresponding Block and Mix reductions match or exceed these gaps.} The sole exception is GIFT-Eval MSIS under Random masking, which increases from 0.471 to 0.486. One possible explanation is that the dispersed corruption induced by Random masking produces comparatively simple pretraining tasks, making the effect of more stable normalized supervision less pronounced for this particular metric. By contrast, Mix combines dispersed and contiguous corruption and yields the largest average relative improvement across the eight metrics, including reductions of \textbf{3.15\%}, \textbf{3.93\%}, \textbf{2.89\%}, and \textbf{5.19\%} in GIFT-Eval MASE, CRPS, sMAPE, and MSIS, respectively. The strongest absolute results are distributed across Block and Mix: Block+MiMS achieves the best TIME MASE, CRPS, and MSIS and the best GIFT-Eval MSIS, while Mix+MiMS obtains the best TIME sMAPE and the remaining best GIFT-Eval scores. Overall, MiMS benefits different corruption geometries, with Block and Mix attaining complementary metric-wise optima.

\begin{table}[tb]
\centering
\small
\setlength{\tabcolsep}{2.5pt}
\begin{tabular}{lllcccc}
\toprule
& & & \multicolumn{2}{c}{TIME} & \multicolumn{2}{c}{GIFT-Eval} \\
\cmidrule(lr){4-5}\cmidrule(lr){6-7}
Model & Protocol & Sampler & MASE & CRPS & MASE & CRPS \\
\midrule
Moirai2 & Block & Base & 0.706 & 0.588 & 0.818 & \textbf{0.543} \\
        &       & MiMS & \textbf{0.704} & \textbf{0.583} & \textbf{0.803} & 0.544 \\
        & Mix   & Base & 0.706 & 0.589 & 0.787 & 0.532 \\
        &       & MiMS & \textbf{0.702} & \textbf{0.581} & \textbf{0.779} & \textbf{0.526} \\
TiRex   & Block & Base & 0.794 & 0.652 & 0.914 & 0.607 \\
        &       & MiMS & \textbf{0.777} & \textbf{0.642} & \textbf{0.875} & \textbf{0.587} \\
        & Mix   & Base & 0.796 & 0.656 & 0.906 & 0.607 \\
        &       & MiMS & \textbf{0.777} & \textbf{0.641} & \textbf{0.885} & \textbf{0.587} \\
\bottomrule
\end{tabular}
\caption{Across-architecture Base--MiMS results. Lower is better; bold marks paired winners.}
\label{tab:architecture-results}
\end{table}

\begin{figure}[t]
    \centering
    \includegraphics[width=\columnwidth]{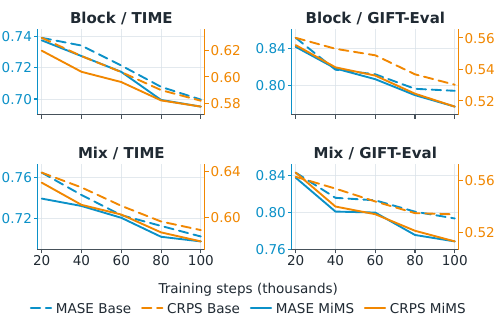}
    \caption{Checkpoint-wise MASE and CRPS for Base (dashed) and MiMS (solid) under Block and Mix masking on TIME and GIFT-Eval. Lower is better; MiMS delivers consistent gains across nearly all checkpoint-wise comparisons.}
    \label{fig:training-trajectory}
\end{figure}

\paragraph{Training-trajectory consistency.} To further assess whether these gains persist throughout training, we evaluate checkpoints at 20K-step intervals and report MASE and CRPS for Base and MiMS models in Figure~\ref{fig:training-trajectory}. Errors decrease over training under both Block and Mix masking. Across TIME and GIFT-Eval, MiMS consistently outperforms its paired Base model on both metrics from 40K steps onward, with particularly pronounced separation on GIFT-Eval at checkpoints. The agreement across protocols, metrics, and training stages indicates that the final improvements reflect a sustained advantage along the pretraining trajectory rather than an isolated final-checkpoint fluctuation. Because adjacent checkpoints are correlated, these trajectories provide complementary evidence of consistency alongside the paired comparisons in Table~\ref{tab:main-results}.

\paragraph{Across-architecture validation.} We further evaluate MiMS on Moirai2~\cite{moirai2} and TiRex~\cite{tirex} under Block and Mix masking. Table~\ref{tab:architecture-results} shows that MiMS improves most paired metrics across both architectures and protocols. The gains span both protocols and are most consistent on TiRex, suggesting that MiMS can benefit different model designs while its effect size reflects architecture- and protocol-specific interactions. These results support MiMS's transfer beyond encoder-only models.

\subsection{Ablation Studies}

\paragraph{Mean and scale risk components.} We isolate the two terms in Equation~\ref{eq:combined-risk} using scale-only, mean-only, and the default combined weighting, with $\lambda=4$ fixed. As shown in Table~\ref{tab:risk-ablation}, scale-only outperforms mean-only in all eight protocol--benchmark--metric comparisons, indicating that scale mismatch provides the stronger selection signal in these settings. Combining both components matches or improves upon scale-only throughout, suggesting that mean risk contributes modest but complementary information.

\begin{table}[t]
\centering
\setlength{\tabcolsep}{3.5pt}
\begin{tabular}{llcccc}
\toprule
& & \multicolumn{2}{c}{TIME} & \multicolumn{2}{c}{GIFT-Eval} \\
\cmidrule(lr){3-4}\cmidrule(lr){5-6}
Protocol & Variant & MASE & CRPS & MASE & CRPS \\
\midrule
Block & w/o mean  & 0.697 & 0.577 & 0.781 & 0.516 \\
      & w/o scale & 0.698 & 0.581 & 0.788 & 0.521 \\
      & \textbf{default} & \textbf{0.695} & \textbf{0.577} & \textbf{0.777} & \textbf{0.516} \\
Mix   & w/o mean  & 0.698 & 0.581 & 0.770 & 0.515 \\
      & w/o scale & 0.700 & 0.587 & 0.777 & 0.520 \\
      & \textbf{default} & \textbf{0.698} & \textbf{0.579} & \textbf{0.768} & \textbf{0.513} \\
\bottomrule
\end{tabular}
\caption{Ablation results for the mean and scale risk components. Lower is better.}
\label{tab:risk-ablation}
\end{table}

\begin{figure}[t]
    \centering
    \includegraphics[width=\columnwidth]{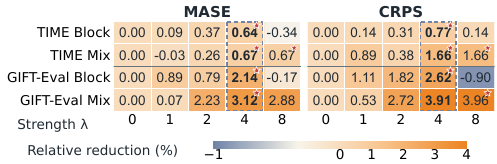}
    \caption{Relative MASE and CRPS reductions across selection strengths; higher is better. Boxes mark the default $\lambda=4$, and stars mark the best setting.}
    \label{fig:lambda-ablation}
\end{figure}

\paragraph{Selection strength.} We further evaluate how the selection strength $\lambda$ affects downstream performance by varying $\lambda\in\{0,1,2,4,8\}$, where $\lambda=0$ recovers the risk-neutral base proposal and $\lambda=4$ is the default. As shown in Figure~\ref{fig:lambda-ablation}, performance generally improves as $\lambda$ increases to $4$, which is best or tied for best in seven of the eight benchmark--protocol--metric comparisons. At $\lambda=8$, the regressions in TIME--Block MASE and both GIFT-Eval--Block metrics suggest that overly concentrated selection can reduce corruption diversity and thereby impair generalization.

\paragraph{Target transforms.} We further test MiMS with the widely used $\mathrm{asinh}$ transform under Block and Mix masking. Table~\ref{tab:transform-ablation} shows that MiMS remains beneficial with $\mathrm{asinh}$, but its gains are smaller than with BulkCal in every matched comparison. This consistent attenuation indirectly suggests that global compression can obscure informative differences in normalized target coordinates, making downstream performance less sensitive to MiMS's improvements.

\begin{table}[t]
\centering
\small
\setlength{\tabcolsep}{3pt}
\begin{tabular}{llcccc}
\toprule
& & \multicolumn{2}{c}{TIME} & \multicolumn{2}{c}{GIFT-Eval} \\
\cmidrule(lr){3-4}\cmidrule(lr){5-6}
Transform & Protocol & $\Delta$MASE & $\Delta$CRPS & $\Delta$MASE & $\Delta$CRPS \\
\midrule
BulkCal          & Block & 7.14 & 8.59  & 21.41 & 26.42 \\
                 & Mix   & 7.11 & 16.98 & 31.53 & 39.33 \\
$\mathrm{asinh}$ & Block & 2.87 & 6.88  & 12.90 & 16.98 \\
                 & Mix   & 5.68 & 3.41  & 12.82 & 13.38 \\
\bottomrule
\end{tabular}
\caption{Relative MiMS gains over the paired Base sampler, reported in parts per thousand; higher is better.}
\label{tab:transform-ablation}
\end{table}

\subsection{Mechanism Analysis}

\begin{figure}[t]
    \centering
    \includegraphics[width=\columnwidth]{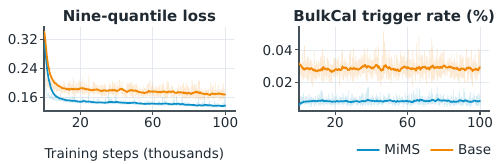}
    \caption{Training loss (left) and BulkCal trigger rate (right) under Mix masking.}
    \label{fig:mechanism-trajectories}
\medskip
    \includegraphics[width=\columnwidth]{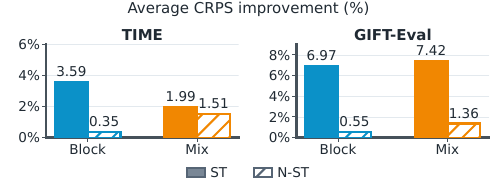}
    \caption{Average relative CRPS gains of MiMS over Base under Block and Mix masking. Solid ST and hatched N-ST bars denote stationary and non-stationary series.}
    \label{fig:dataset-analysis}
\end{figure}

\paragraph{Target-coordinate mismatch during training.} As shown in Figure~\ref{fig:mechanism-trajectories}, we plot the training-loss trajectory and BulkCal trigger rate under Mix masking. MiMS maintains lower nine-quantile training loss and a lower trigger rate than Base throughout pretraining. The lower trigger rate keeps a larger share of normalized targets within BulkCal's exact-linear region, preserving target variation and making the numerical difficulty of reconstruction more faithful to the underlying temporal content. Together, the reduced exposure beyond the threshold and training loss indicate better-conditioned, more informative supervision and a more favorable optimization trajectory, complementing the downstream gains in Table~\ref{tab:main-results}.

\paragraph{Downstream variation across temporal regimes.} We partition benchmark test series into stationary and non-stationary groups using the KPSS test~\cite{KPSS} and compute the average relative CRPS gain of MiMS over Base within each group. Figure~\ref{fig:dataset-analysis} shows improvements in both groups under Block and Mix masking on TIME and GIFT-Eval. The consistently larger gains for stationary series indicate that the magnitude of improvement varies with temporal regime.

\section{Conclusion}

In this work, we identify target-coordinate mismatch in normalized masked pretraining, where a mask determines both the reconstruction task and the coordinates of its hidden targets. MiMS reduces this mismatch before target construction, while BulkCal preserves a calibrated linear target bulk afterward. Across four protocols on TIME and GIFT-Eval, MiMS improves the paired Base sampler in most comparisons.

\section*{Ethical Statement}

Deployment of time-series forecasting models in consequential applications requires domain-specific validation and human oversight to mitigate harm from inaccurate predictions. AI tools assisted manuscript preparation; the authors verified all outputs and retain full responsibility.

\section*{Acknowledgments}

The authors appreciate the financial support by the National Natural Science Foundation of China (Grant No. 62602367), the Key R\&D Program of Shandong Province, China (Grant No. 2026CXPT049), and the Jinan-NTU Green Technology Research Institute (GreenTRI).

\bibliography{aaai2027}

\twocolumn[{\centering\LARGE\bfseries Appendix\par\vspace{28pt}}]
\appendix
\setcounter{secnumdepth}{2}

\section{Proofs and Derivations}

\subsection{Effects of Coordinate Mismatch on Target Centering and Pinball-Loss Scaling}
\label{app:target-centering}

\paragraph{Target centering.}
Let $n_v(m)$ and $n_h(m)$ be the numbers of finite visible and hidden observations under a realized mask $m$, with $n_v(m),n_h(m)>0$. Define the realized masked fraction as $p_m=n_h(m)/(n_v(m)+n_h(m))$, and let $\mu_v(m)$, $\mu_h(m)$, and $\mu_f$ denote the visible-subset, hidden-subset, and full-series means. Since the visible and hidden subsets partition the finite observations,
\begin{equation*}
\mu_f=(1-p_m)\mu_v(m)+p_m\mu_h(m).
\end{equation*}
It follows that the mean of the normalized hidden targets $z_{v,t}(m)=(x_t-\mu_v(m))/\sigma_v(m)$ is
\begin{equation}
\begin{aligned}
\overline z_h(m)
&:=\frac{1}{n_h(m)}\sum_{t\in m}z_{v,t}(m)\\
&=\frac{\mu_h(m)-\mu_v(m)}{\sigma_v(m)}\\
&=\frac{\mu_f-\mu_v(m)}{p_m\sigma_v(m)}
=\frac{b_m}{p_m}.
\end{aligned}
\label{eq:hidden-target-center}
\end{equation}
Here, $b_m=(\mu_f-\mu_v(m))/\sigma_v(m)$ is the affine origin shift from the full-series coordinates to the visible-subset coordinates. Equation~\ref{eq:hidden-target-center} connects this reference-level mean mismatch to the location of the hidden targets: at a fixed masked fraction, $b_m$ determines their mean relative to the zero-centered visible context.

\paragraph{Pinball-loss scaling.}
Consider a raw target $y$ and fixed raw-space predictive quantiles $\widehat{y}_{\tau}$ for a finite set of quantile levels $\mathcal{Q}\subset(0,1)$. The two coordinate maps satisfy
\begin{equation*}
C_m(u)=a_m C_f(u)+b_m,
\qquad
a_m=\frac{\sigma_f}{\sigma_v(m)}>0.
\end{equation*}
For the pinball function $\rho_\tau(e)=e\bigl(\tau-\mathbb{I}\{e<0\}\bigr)$, define the corresponding residuals as
\begin{equation*}
e_{m,\tau}=C_m(y)-C_m(\widehat{y}_{\tau}),
\qquad
e_{f,\tau}=C_f(y)-C_f(\widehat{y}_{\tau}).
\end{equation*}
Because the additive term $b_m$ cancels within each residual, $e_{m,\tau}=a_m e_{f,\tau}$. The positive homogeneity $\rho_\tau(ae)=a\rho_\tau(e)$ for $a>0$ then gives
\begin{equation*}
\begin{aligned}
\mathcal{L}^{\mathcal{Q}}_{\mathrm{pin},m}
&=\frac{1}{|\mathcal{Q}|}\sum_{\tau\in\mathcal{Q}}\rho_\tau(e_{m,\tau})\\
&=a_m\frac{1}{|\mathcal{Q}|}\sum_{\tau\in\mathcal{Q}}\rho_\tau(e_{f,\tau})
=a_m\mathcal{L}^{\mathcal{Q}}_{\mathrm{pin},f}.
\end{aligned}
\end{equation*}
Thus, before a nonlinear target transform, a coordinate-unit change scales the pinball loss of the same raw residual linearly by $a_m$. The relation remains exact when both compared coordinates fall within BulkCal's exact-linear region. In the nonlinear continuation, local scaling also depends on the transform geometry. Holding the raw prediction fixed isolates this coordinate effect.

\subsection{Extreme-Growth Scale for the BulkCal Threshold}
\label{app:bulkcal-threshold}

Let $G_1,\ldots,G_L$ be independent standard-normal reference variables, and define $M_L=\max_{1\leq i\leq L}|G_i|$. For any fixed $\epsilon>0$, applying the Gaussian tail bound followed by a union bound gives
\begin{equation*}
\begin{aligned}
&\Pr\!\left(M_L>(1+\epsilon)\sqrt{2\log L}\right)\\
&\quad\leq 2L\exp\!\left(-(1+\epsilon)^2\log L\right)
\longrightarrow 0.
\end{aligned}
\end{equation*}
For the corresponding lower bound, independence and the Gaussian Mills-ratio lower bound give
\begin{equation*}
\begin{aligned}
&\Pr\!\left(M_L\leq(1-\epsilon)\sqrt{2\log L}\right)\\
&\quad\leq
\exp\!\left[-2L\,\overline{\Phi}
\!\left((1-\epsilon)\sqrt{2\log L}\right)\right]
\longrightarrow 0,
\end{aligned}
\end{equation*}
where $\overline{\Phi}$ denotes the standard-normal survival function. Together, these bounds imply $M_L/\sqrt{2\log L}\to1$ in probability under the reference model. Thus, $\sqrt{2\log L}$ characterizes the growth of the largest absolute value among $L$ standardized Gaussian references. BulkCal adopts this scale as a deterministic length calibration for its exact-linear boundary. Based on this Gaussian-reference calibration, we conservatively set $k=4$ throughout.

\section{Dataset Details}
\label{app:datasets}

\subsection{Dataset List}

The pretraining corpus comprises 74 publicly available real-world datasets drawn primarily from LOTSA~\cite{Moirai} and UTSD~\cite{Timer}. We filter the source collections by removing duplicate and evaluation-overlapping data, discarding sequences too short for the pretraining setup, and applying a missing-value heuristic that retains usable subsequences whenever possible. Appendix~\ref{app:preprocessing} details the filtering criteria and preprocessing procedure. As summarized alphabetically in Tables~\ref{tab:dataset-list-1} and~\ref{tab:dataset-list-2}, the resulting corpus spans energy, transportation, cloud operations, health, climate, environmental, financial, web, and Internet-of-Things domains, with original sampling intervals ranging from milliseconds to weeks. The \emph{Source} column identifies and cites the archive, library, benchmark, or release from which each dataset was obtained.

Multiple datasets may share one citation when they were obtained from the same documented collection or benchmark. Such shared provenance does not imply that the datasets have the same generating process or statistical properties. In the tables, ``s,'' ``min,'' ``h,'' ``d,'' and ``w'' denote seconds, minutes, hours, days, and weeks, respectively; ``irregular'' denotes datasets for which no single fixed sampling interval is specified by the source.

\subsection{Preprocessing Pipeline and Algorithm}
\label{app:preprocessing}

\paragraph{Initial screening.} We construct the pretraining corpus in two stages. The first stage screens the source collections before sequence-level processing. We remove duplicate datasets and series shared by LOTSA and UTSD, exclude data overlapping with the source datasets of GIFT-Eval or TIME to prevent evaluation leakage, and discard sequences shorter than 160 observations. These operations are applied before the corpus is converted to a common univariate representation.

\paragraph{Univariate conversion and missing-value handling.} In the second stage, we convert each target variable into an independent univariate sequence and treat dataset covariates as auxiliary variables, removing duplicate covariates before conversion. All pretraining instances in our experiments are therefore univariate. This representation provides a common training interface across datasets with heterogeneous variable schemas while allowing informative auxiliary signals to contribute additional training sequences. Missing observations create a tradeoff between data utilization and sequence integrity: discarding every incomplete sequence would waste substantial valid temporal context, whereas bridging long gaps or retaining heavily incomplete intervals could produce poorly supported training samples. For a length-$L$ sequence, a brute-force search over all collections of up to $k$ candidate intervals examines $O(L^{2k})$ combinations, making complete enumeration impractical at corpus scale. We therefore use the longest-first heuristic in Algorithm~\ref{alg:nan-slicing} to recover long usable subsequences subject to explicit continuity, missingness, and length constraints. Long missing runs act as boundaries, the missing-value ratio limits contamination by shorter gaps, and the minimum-length requirement ensures sufficient temporal context for pretraining. Initializing the finite runs and their priority queue requires $O(L\log L)$ time. Under typical missingness patterns, where each retained interval makes a bounded number of expansion attempts before reaching a boundary or the missing-ratio limit, the average-case complexity is $O(L\log L+kL)$; with the fixed $k=3$, this reduces to $O(L\log L)$. In the worst case, many short alternating finite and missing runs cause repeated scans of progressively larger intervals, giving $O(kL^2)$ time, or $O(L^2)$ for fixed $k$, and $O(L)$ memory. The procedure thus avoids combinatorial enumeration while retaining up to three qualifying subsequences from each input without admitting intervals dominated or fragmented by missing observations. Before computing normalization and candidate-risk statistics, remaining missing values in the retained sequences are causally imputed. Both full-series and visible-subset statistics include the imputed values.

\begin{algorithm}[t]
\caption{NaN-Aware Sequence Slicing}
\label{alg:nan-slicing}
\begin{algorithmic}[1]
\REQUIRE Sequence $x$; minimum length $\ell_{\min}=160$; hard-gap length $g=31$; maximum missing ratio $\rho=0.1$; maximum outputs $k=3$
\STATE Mark all missing or configured invalid observations in $x$
\STATE Treat missing runs of length $\geq g$ as hard boundaries
\STATE Insert every maximal finite run into a max-heap keyed by its length
\STATE Initialize the retained interval set $\mathcal{S}\leftarrow\varnothing$
\WHILE{the heap is nonempty and $|\mathcal{S}|<k$}
    \STATE Pop the longest finite run that is not covered by an interval in $\mathcal{S}$
    \WHILE{either side has an unchecked finite run}
        \STATE Select the longer adjacent finite run and the intervening gap
        \IF{the expanded interval crosses a hard boundary or has missing ratio $\geq\rho$}
            \STATE Disable expansion in that direction
        \ELSE
            \STATE Accept the expansion
        \ENDIF
    \ENDWHILE
    \STATE Add the expanded interval to $\mathcal{S}$
\ENDWHILE
\STATE Remove intervals shorter than $\ell_{\min}$, sort the remainder by length, and return the longest $k$
\end{algorithmic}
\end{algorithm}

\paragraph{Stochastic temporal reversal.} During final training-example construction, we independently reverse each retained sequence along the temporal axis with probability $0.5$. This stochastic augmentation balances the two temporal orientations in expectation, thereby removing systematic directional trend preference from the pretraining corpus. Prior work instead deterministically augments the corpus by pairing each sequence with a temporally reversed copy~\cite{Timer-s1,Timer}. In our experiments, stochastic reversal yields more robust performance than this duplication-based alternative.

\section{Implementation Details}

\subsection{Model Details}
\label{app:models}

We implement the primary PatchTST-FM model~\cite{PatchTST-FM-R1} using the 128M-parameter Transformer configuration summarized in Table~\ref{tab:patchtst-model-details}, where $d_{\mathrm{model}}$ denotes the hidden dimension. The model tokenizes each variate into nonoverlapping patches and applies bidirectional attention over the observed tokens. Moirai2~\cite{moirai2} uses a similar implementation and parameter count, with the attention mask replaced by a causal mask together with the necessary corresponding components.

\begin{table}[t]
\centering
\small
\setlength{\tabcolsep}{8pt}
\begin{tabular}{ll}
\toprule
Setting & PatchTST-FM \\
\midrule
Params. & 128M \\
$d_{\mathrm{model}}$ & 1024 \\
\# Layers & 10 \\
\# Heads & 16 \\
Patch size & 32 \\
Max tokens & 512 \\
Max input values & 16,384 \\
Attn. mask & Bidirectional \\
Dropout & 0.0 \\
\# Quantiles & 9 \\
\bottomrule
\end{tabular}
\caption{Model configuration for the primary PatchTST-FM implementation.}
\label{tab:patchtst-model-details}
\end{table}

For the additional cross-architecture evaluation, we follow the official 35M-parameter TiRex~\cite{tirex} configuration summarized in Table~\ref{tab:tirex-model-details}, where $d_{\mathrm{in}}$ and $d_{\mathrm{FFN}}$ denote the input-projection and gated feed-forward dimensions, respectively. TiRex replaces the Transformer backbone with stacked xLSTM blocks while retaining the same patch size and nine-quantile prediction objective used in the other experiments.

\begin{table}[t]
\centering
\small
\setlength{\tabcolsep}{8pt}
\begin{tabular}{ll}
\toprule
Setting & TiRex \\
\midrule
Params. & 35M \\
$d_{\mathrm{model}}$ & 512 \\
\# xLSTM blocks & 12 \\
\# sLSTM heads & 4 \\
Patch size & 32 \\
Max tokens & 64 \\
Max input values & 2,048 \\
$d_{\mathrm{in}}$ & 2048 \\
$d_{\mathrm{FFN}}$ & 1408 \\
Dropout & 0.0 \\
\# Quantiles & 9 \\
\bottomrule
\end{tabular}
\caption{Model configuration for TiRex following its official 35M-parameter setting.}
\label{tab:tirex-model-details}
\end{table}

All architectures are pretrained for the same 100K optimization steps. TiRex has lower parallel efficiency and consequently requires more wall-clock training time under this matched step budget. The cross-architecture evaluation therefore controls the optimization budget while not granting TiRex an advantage through reduced computational expenditure, providing a reasonably fair comparison despite the architectural differences. For zero-shot evaluation, PatchTST-FM and Moirai2 use a history length of 8,192, whereas TiRex uses 2,048.

\subsection{Masking Protocol Details}
\label{app:masking}

We instantiate the proposal interface defined in the main text with Random, Continuous, Block, and Mix protocols. Each length-$L$ sequence is first partitioned into $N$ complete, nonoverlapping patches, denoted by $P_1,\ldots,P_N$. All candidate spaces and masking budgets below are defined over these $N$ patch positions; selecting a patch masks all of its finite values. We first sample the masking ratio as
\begin{equation*}
r\sim\operatorname{Unif}[r_{\min},r_{\max}],
\qquad
r_{\min}=0.15,\quad r_{\max}=0.5,
\end{equation*}
and convert it to the integer patch budget
\begin{equation*}
K(r,N)=\max\{1,\operatorname{round}(Nr)\}.
\end{equation*}
Each protocol applies a patch mask to the univariate sequence constituting a training instance. For the Base sampler, $\pi_F$ is uniform over the legal candidate space $\mathcal{C}_F(x,r)$. MiMS preserves that space and the protocol-specific composition rule $\mathcal{A}_F$, but replaces the uniform candidate preference with the exponentially tilted proposal $q_{F,\lambda}$ defined in the main text. When multiple corruption units are required, they are sampled without replacement.

\paragraph{Random masking.} This protocol directly follows the position-wise random masking used in existing time-series pretraining methods~\cite{moirai2,Moment}. Each patch position is a legal corruption unit:
\begin{equation*}
\mathcal{C}_{\mathrm{Random}}(x,r)
=
\bigl\{\{j\}:j=1,\ldots,N\bigr\}.
\end{equation*}
The composition rule samples $K(r,N)$ distinct units and takes their union,
\begin{equation*}
m=\bigcup_{c\in S}c,
\qquad
S\subseteq\mathcal{C}_{\mathrm{Random}}(x,r),
\qquad
|S|=K(r,N).
\end{equation*}
Base samples $S$ uniformly without replacement. MiMS uses the same candidate set and cardinality while sampling without replacement according to the candidate weights induced by $q_{\mathrm{Random},\lambda}$.

\paragraph{Continuous masking.} This protocol is a randomized generalization of the contiguous masking used in existing work~\cite{Moirai,Chronos2}. Prior designs commonly fix the masked span at the end of the observed sequence to directly emulate forecasting, whereas we allow the span to begin at any legal patch position. Let $K=K(r,N)$. Each candidate is a contiguous window of $K$ patches:
\begin{equation*}
c_s=\{s,s+1,\ldots,s+K-1\},
\qquad
s=1,\ldots,N-K+1,
\end{equation*}
giving
\begin{equation*}
\mathcal{C}_{\mathrm{Continuous}}(x,r)
=
\{c_s:s=1,\ldots,N-K+1\}.
\end{equation*}
The composition rule selects exactly one candidate and sets $m=c_s$. Base samples its start position uniformly. MiMS assigns risk to each complete window using the statistics of the observations remaining visible after that window is removed, and samples one window according to $q_{\mathrm{Continuous},\lambda}$. Thus, a window is treated as one corruption unit rather than as a collection of independently scored positions.

\paragraph{Block masking.} This protocol adapts the block construction of CPM~\cite{tirex,PatchTST-FM-R1} by replacing independent blockwise Bernoulli sampling with uniform sampling without replacement under a fixed patch budget. The block size is measured in patches, and we set $B_{\max}=4$ throughout all experiments. To retain at least one visible patch, we first clip the nominal patch budget as
\begin{equation*}
K_B=\min\{\max\{\operatorname{round}(Nr),1\},N-1\}.
\end{equation*}
The admissible maximum block size is then
\begin{equation*}
\widehat B_{\max}
=
\min\{B_{\max},K_B,N-K_B\},
\end{equation*}
which keeps the protocol well-defined even when the configured $B_{\max}$ exceeds the available patch sequence length or either side of the masked--visible partition. We sample
\begin{equation*}
B\sim\operatorname{Unif}\{1,\ldots,\widehat B_{\max}\}.
\end{equation*}
The legal candidates are the nonoverlapping complete patch blocks
\begin{equation*}
c_j=\{jB+1,\ldots,(j+1)B\},
\qquad
j=0,\ldots,\left\lfloor\frac{N}{B}\right\rfloor-1,
\end{equation*}
so that
\begin{equation*}
\mathcal{C}_{\mathrm{Block}}(x,r)
=
\left\{c_j:
j=0,\ldots,\left\lfloor\frac{N}{B}\right\rfloor-1
\right\}.
\end{equation*}
The number of selected blocks is
\begin{equation*}
J
=
\min\left\{
\max\left\{1,\left\lfloor\frac{K_B}{B}\right\rfloor\right\},
\left\lfloor\frac{N}{B}\right\rfloor
\right\}.
\end{equation*}
The composition rule samples $J$ distinct blocks and returns their union,
\begin{equation*}
m=\bigcup_{c\in S}c,
\qquad
S\subseteq\mathcal{C}_{\mathrm{Block}}(x,r),
\qquad
|S|=J.
\end{equation*}
Consequently, the realized mask contains $JB$ patches, which can be fewer than the nominal patch budget $K_B$ when $K_B$ is not divisible by $B$. A suffix shorter than one complete block is not included in the block candidate space. Base and MiMS share the sampled $B$, the block count $J$, and the union rule; they differ only in the relative probabilities assigned to the legal blocks.

\paragraph{Mix masking.} Mix first selects Random or Continuous with equal probability and then constructs and samples a mask using the corresponding protocol:
\begin{equation*}
m\sim
\mathcal{A}_{G}
\left(
\mathcal{C}_{G}(x,r),
\pi_{G}(\cdot\mid x,r),
r
\right)
\end{equation*}
for Base, or with $\pi_G$ replaced by $q_{G,\lambda}$ for MiMS. MiMS therefore reweights candidates only within the selected constituent protocol and leaves the $1{:}1$ mixture probability unchanged.

\paragraph{Implementation of candidate statistics.} Candidate statistics are computed over the finite values of each preprocessed univariate training sequence, including causally imputed values. Counts, sums, and squared sums are aggregated over patch positions and within-patch values. Since each training instance contains one variate, pooled and per-variate statistics coincide. Continuous-window moments are obtained using prefix sums over patches. For single-patch and block candidates, counterfactual visible moments are obtained by subtracting the candidate moments from the full-instance moments. This realizes the $O(L+C)$ candidate assessment described in the main text, where $C=|\mathcal{C}_F(x,r)|$. The low-visible-scale flag used by the implementation is diagnostic only and does not alter the candidate support or add a penalty to the risk. Setting $\lambda=0$ recovers the Base proposal under every protocol.

\begin{table*}[p]
\centering
\small
\setlength{\tabcolsep}{5pt}
\renewcommand{\arraystretch}{1.48}
\begin{tabular}{llll}
\toprule
Dataset & Source & Domain & Frequency \\
\midrule
Alibaba Cluster Trace 2018 & CloudOps TSF~\cite{woo2023pushing} & CloudOps & 5 min \\
AtrialFibrillation & UEA Archive~\cite{Bagnall2018UEA} & Health & 0.008 s \\
AustraliaRainfall & TSER~\cite{tan2021time} & Nature & 1 h \\
Azure VM Traces 2017 & CloudOps TSF~\cite{woo2023pushing} & CloudOps & 5 min \\
BDG-2 Bear & BuildingsBench~\cite{emami2023buildingsbench} & Energy & 1 h \\
BDG-2 Bull & ProEnFo~\cite{wang2023benchmarks} & Energy & 1 h \\
BDG-2 Cockatoo & ProEnFo~\cite{wang2023benchmarks} & Energy & 1 h \\
BDG-2 Fox & BuildingsBench~\cite{emami2023buildingsbench} & Energy & 1 h \\
BDG-2 Hog & ProEnFo~\cite{wang2023benchmarks} & Energy & 1 h \\
BDG-2 Panther & BuildingsBench~\cite{emami2023buildingsbench} & Energy & 1 h \\
BDG-2 Rat & BuildingsBench~\cite{emami2023buildingsbench} & Energy & 1 h \\
Beijing Air Quality & UCI Repository~\cite{ChenBeijingAir} & Nature & 1 h \\
BeijingPM25Quality & TSER~\cite{tan2021time} & Nature & 1 h \\
BenzeneConcentration & TSER~\cite{tan2021time} & Nature & 1 h \\
BIDMC32HR & TSER~\cite{tan2021time} & Health & 0.008 s \\
Bitcoin & Monash Archive~\cite{GodahewaBWHM21} & Econ/Fin & 1 d \\
Borealis & BuildingsBench~\cite{emami2023buildingsbench} & Energy & 1 h \\
Borg Cluster Data 2011 & CloudOps TSF~\cite{woo2023pushing} & CloudOps & 5 min \\
Buildings900K & BuildingsBench~\cite{emami2023buildingsbench} & Energy & 1 h \\
CDC FluView WHO NREVSS & CDC FluView~\cite{cdcFluView} & Healthcare & 1 w \\
CMIP6 & ClimateLearn~\cite{nguyen2023climatelearn} & Climate & 6 h \\
Covid Mobility & Monash Archive~\cite{GodahewaBWHM21} & Transport & 1 d \\
Covid19 Energy & ProEnFo~\cite{wang2023benchmarks} & Energy & 1 h \\
EigenWorms & TSER~\cite{tan2021time} & Nature & irregular \\
Elecdemand & Monash Archive~\cite{GodahewaBWHM21} & Energy & 30 min \\
ELF & ProEnFo~\cite{wang2023benchmarks} & Energy & 1 h \\
ERA5 & ClimateLearn~\cite{nguyen2023climatelearn} & Climate & 1 h \\
Extended Web Traffic & Monash Archive~\cite{GodahewaBWHM21} & Web & 1 d \\
HZMetro & LibCity~\cite{libcitylong} & Transport & 15 min \\
IDEAL & BuildingsBench~\cite{emami2023buildingsbench} & Energy & 1 h \\
IEEEPPG & TSER~\cite{tan2021time} & Health & 0.008 s \\
LargeST & LargeST~\cite{liu2023largest} & Transport & 5 min \\
London Smart Meters & Monash Archive~\cite{GodahewaBWHM21} & Energy & 30 min \\
Los-Loop & LibCity~\cite{libcitylong} & Transport & 5 min \\
Low Carbon London & BuildingsBench~\cite{emami2023buildingsbench} & Energy & 1 h \\
MotorImagery & UEA Archive~\cite{Bagnall2018UEA} & Health & 0.001 s \\
Oikolab Weather & Monash Archive~\cite{GodahewaBWHM21} & Climate & 1 h \\
\bottomrule
\end{tabular}
\caption{Datasets used for pretraining, listed alphabetically (part 1 of 2). Frequencies describe the source data before preprocessing.}
\label{tab:dataset-list-1}
\end{table*}

\begin{table*}[p]
\centering
\small
\setlength{\tabcolsep}{5pt}
\renewcommand{\arraystretch}{1.48}
\begin{tabular}{llll}
\toprule
Dataset & Source & Domain & Frequency \\
\midrule
PDB & ProEnFo~\cite{wang2023benchmarks} & Energy & 1 h \\
Pedestrian Counts & Monash Archive~\cite{GodahewaBWHM21} & Transport & 1 h \\
PEMS Bay & LibCity~\cite{libcitylong} & Transport & 5 min \\
PEMS03 & LibCity~\cite{libcitylong} & Transport & 5 min \\
PEMS04 & LibCity~\cite{libcitylong} & Transport & 5 min \\
PEMS07 & LibCity~\cite{libcitylong} & Transport & 5 min \\
PEMS08 & LibCity~\cite{libcitylong} & Transport & 5 min \\
Phoneme & TSER~\cite{tan2021time} & Nature & irregular \\
PigArtPressure & UCR Archive~\cite{UCRArchive2018} & Health & irregular \\
PigCVP & UCR Archive~\cite{UCRArchive2018} & Health & 0.008 s \\
Project Tycho & Original release~\cite{vanpanhuis2018project} & Healthcare & 1 w \\
Q-Traffic & LibCity~\cite{libcitylong} & Transport & 15 min \\
Residential Load Power & Original release~\cite{bergmeir2023residential} & Energy & 1 min \\
Residential PV Power & Original release~\cite{bergmeir2023residential} & Energy & 1 min \\
Rideshare & Monash Archive~\cite{GodahewaBWHM21} & Transport & 1 h \\
Sceaux & BuildingsBench~\cite{emami2023buildingsbench} & Energy & 1 h \\
SEED & Original release~\cite{zheng2015investigating} & Health & 0.005 s \\
SelfRegulationSCP1 & UEA Archive~\cite{Bagnall2018UEA} & Health & 0.004 s \\
SelfRegulationSCP2 & UEA Archive~\cite{Bagnall2018UEA} & Health & 0.004 s \\
SENSORDATA & UTSD~\cite{Timer} & IoT & 0.02 s \\
SHMetro & LibCity~\cite{libcitylong} & Transport & 15 min \\
SMART & BuildingsBench~\cite{emami2023buildingsbench} & Energy & 1 h \\
Solar Power & Monash Archive~\cite{GodahewaBWHM21} & Energy & 4 s \\
Spanish Energy and Weather & ProEnFo~\cite{wang2023benchmarks} & Energy & 1 h \\
StarLightCurves & TSER~\cite{tan2021time} & Nature & irregular \\
Subseasonal & SubseasonalClimateUSA~\cite{mouatadid2023subseasonalclimateusa} & Climate & 1 d \\
Subseasonal Precipitation & SubseasonalClimateUSA~\cite{mouatadid2023subseasonalclimateusa} & Climate & 1 d \\
Sunspot & Monash Archive~\cite{GodahewaBWHM21} & Nature & 1 d \\
Taxi & GluonTS~\cite{alexandrov2020gluonts} & Transport & 30 min \\
TDBrain & Contrast Everything~\cite{WangHWZ23} & Health & 0.002 s \\
Uber TLC Daily & GluonTS~\cite{alexandrov2020gluonts} & Transport & 1 d \\
Uber TLC Hourly & GluonTS~\cite{alexandrov2020gluonts} & Transport & 1 h \\
Vehicle Trips & Monash Archive~\cite{GodahewaBWHM21} & Transport & 1 d \\
Wiki-Rolling & GluonTS~\cite{alexandrov2020gluonts} & Web & 1 d \\
Wind Farms & Monash Archive~\cite{GodahewaBWHM21} & Energy & 1 min \\
Wind Power & Monash Archive~\cite{GodahewaBWHM21} & Energy & 4 s \\
Worms & TSER~\cite{tan2021time} & Nature & irregular \\
\bottomrule
\end{tabular}
\caption{Datasets used for pretraining, listed alphabetically (part 2 of 2).}
\label{tab:dataset-list-2}
\end{table*}

\end{document}